\documentclass{article}
\usepackage[T1]{fontenc}
\usepackage{spconf,amsmath,graphicx}

\usepackage{enumitem}
\setlist{nosep, leftmargin=14pt}

\usepackage{amsmath,amssymb}
\usepackage{booktabs}
\usepackage{multirow}
\usepackage{pifont}
\usepackage{url}
\usepackage{xcolor}

\title{Center-Surround Differential Learning for Vascular Involvement Grading in Pancreatic Cancer CT}
\name{\begin{tabular}[t]{c}
Alireza Kheyrkhah$^{1}$ \quad Amir Hossein Saleknia$^{1}$ \quad Hyewon Jeong$^{2}$ \\
Reza Azad$^{3}$ \quad Ulas Bagci$^{4}$ \quad Alaa Sulaiman$^{5}$
\end{tabular}}

\address{$^{1}$ Independent Researcher,
$^{2}$ Massachusetts Institute of Technology, USA,\\
$^{3}$ University of Regensburg, Germany,
$^{4}$ Northwestern University, USA,
$^{5}$ Abdora Inc., USA}

\begin{document}
\ninept
\maketitle

\begin{abstract}
Surgical resectbiliy in pancreatic cancer depends largely on the extent of tumor involvement of adjacent blood vessels. An automatic method can instead compute the grade from a segmentation of the tumor and the vessels. However, the grade is determined by the small tumor-vessel interface, which standard training objectives largely neglect. To address this, we propose CSD-NeXt, a lightweight network built on center-surround differential learning. CSD-NeXt has Differential Skip Gate (DSG) which suppresses neighborhood-predictable background information in skip connections to enhance locally distinctive features, and Differential Dice loss (DDICE) which emphasizes structural differences during training. On the PanTS dataset, CSD-NeXt reaches 52.83\% tumor Dice and 76.63\% mean Dice. On CURVAS-PDACVI, CSD-NeXt  reaches 66.55\% tumor Dice and 76.56\% mean Dice, compared with 59.75\% and 73.77\% for MedNeXt-S. Using the prediction of the tumor and five vessels, we further grade vascular involvement into the three clinical classes. With the predicted tumor and the ground-truth vessels, the grade is correct for 87.11\% of the vessels (macro F1 82.28\%), compared with 83.11\% (macro F1 77.08\%) for MedNeXt-S.
\end{abstract}
\section{Introduction}
\label{sec:intro}

The assessment of surgical resectability in pancreatic ductal adenocarcinoma (PDAC) depends largely on the contact between the tumor and the adjacent major vessels, including the celiac trunk, the superior mesenteric artery (SMA), the superior mesenteric vein (SMV) and the portal vein. Clinical guidelines classify this contact by its circumferential angle as no contact, contact of up to $180^\circ$ (abutment), or contact exceeding $180^\circ$ (encasement) \cite{nccn2024pancreatic}. In practice, radiologists estimate this angle visually, which leads to inter-reader variability \cite{zhang2025clinically}.

\begin{figure*}[t]
\centering
\includegraphics[width=\textwidth]{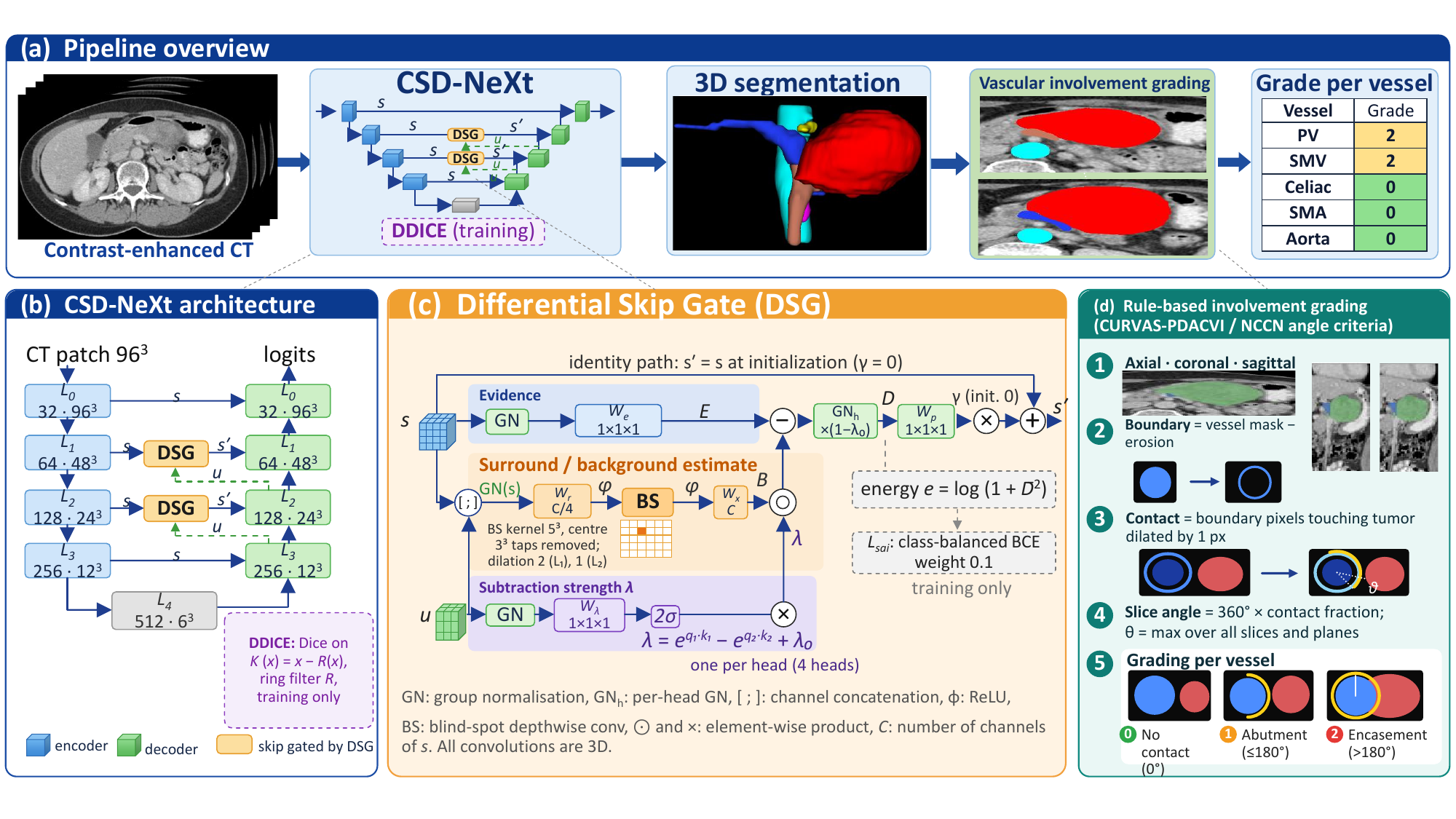}
\caption{\textbf{Overview of CSD-NeXt for pancreatic tumor segmentation and vascular involvement grading.} (a) Method overview. (b) CSD-NeXt, with DSG on the skips of levels 1 and 2; $u$ is the decoder feature of the same level. (c) The DSG block; the dashed branch is used in training only. (d) Rule-based grading of each vessel.}
\label{fig:overview}
\end{figure*}

Currently available automated methods quantify this contact in two steps. They first segment the tumor and each vessel and then compute the contact angle \cite{zhang2025clinically,bereska2024artificial}. Grading accuracy is therefore limited by segmentation quality, and the tumor is the more challenging target owing to its small size and low contrast. Moreover, the grade depends only on the thin interface between the tumor and the vessel. Dice and cross-entropy losses are computed over the entire volume and therefore assign little weight to this region, and high overlap does not guarantee a correct grade \cite{riera2026assessing}.

In this work, we aim to improve tumor segmentation accurately at the tumor-vessel interface. Our approach draws on the principle of center-surround contrast in early vision \cite{marr1980theory} which emphasizes local differences between a voxel and its surrounding neighbors. We propose CSD-NeXt, a lightweight network that applies this principle in both its architecture and its loss function. Because the CURVAS-PDACVI benchmark contains few cases, we pre-train on the larger PanTS dataset and fine-tune on CURVAS-PDACVI. Our contributions are threefold: (1) the Differential Skip Gate (DSG), a skip-connection module that subtracts a learned estimate of the local background so that the decoder receives mainly the locally distinctive features; (2) the Differential Dice loss (DDICE), a parameter-free loss that computes the Dice score after a center-surround filter to focus training on boundaries and thin structures; and (3) an evaluation of tumor segmentation on both datasets and of vascular involvement grading on CURVAS-PDACVI under the clinical definition.

\section{Related Work}
\label{sec:related}

\noindent\textbf{Pancreatic tumor segmentation.} Pancreatic tumors are small, have low contrast and vary in shape, so they are much harder to segment than the pancreas itself. Large datasets such as PANORAMA \cite{alves2024panorama} and PanTS \cite{li2026pants} now provide thousands of annotated scans, and PanTS additionally labels the peripancreatic vessels. Among segmentation models, convolutional networks such as nnU-Net \cite{isensee2021nnu} remain a strong baseline. MedNeXt \cite{roy2023mednext} extends this line with ConvNeXt-style blocks, and TRIUNE-Net \cite{kheyrkhahtriune} targets the varying size and shape of pancreatic tumors. Lightweight networks such as LHU-Net \cite{sadegheih2025lhu}, SuperLightNet \cite{yu2025superlightnet} and SegResNet \cite{myronenko20183d} reduce the model size.

\noindent\textbf{Skip connections and differential features.} In U-Net \cite{ronneberger2015u}, the skip connections pass the full encoder features to the decoder, including large uniform regions that the decoder can already reconstruct. Later variants modify the connectivity between levels or reweight the skips with spatial or channel attention, but, to our knowledge, none removes the component of a feature that is predictable from its neighborhood. Subtracting such a prediction is a well-established principle: center-surround operators detect edges \cite{marr1980theory}, and the Differential Transformer \cite{ye2025differential} subtracts two attention maps to remove shared noise. Blind-spot networks \cite{krull2019noise2void} hide the center pixel so that a model cannot copy its input. DSG combines these ideas in the skip connection.

\noindent\textbf{Losses for small and thin structures.} Because Dice and cross-entropy favor large regions, many alternatives have been proposed \cite{ma2021loss}: some reweight voxels or error types, some penalize the distance to the boundary, and others preserve the connectivity of thin vessels. In contrast, DDICE keeps the Dice score but computes it after a center-surround filter, so it needs no distance map or skeleton.

\noindent\textbf{Automated vascular involvement assessment.} Existing pipelines grade vascular involvement in two steps: they segment the tumor and the vessels and then measure their contact. Viviers et al.~\cite{viviers2023segmentation} and Bereska et al.~\cite{bereska2024artificial} derive the involvement from 3D segmentations, whereas PAN-VIQ~\cite{zhang2025clinically} measures the contact angle on planes perpendicular to the vessel centerline and validates it against surgical findings. We adopt this established two-step approach. Unlike these works, we design the segmentation network specifically for the tumor-vessel boundary and then derive the involvement grade from its output.

\begin{table*}[t]
\centering
\caption{Dice (\%) per class on PanTS (118 test cases) and CURVAS-PDACVI (45 test cases). Best per column in bold.}
\label{tab:main}
\setlength{\tabcolsep}{2pt}
\small
\begin{tabular*}{\textwidth}{@{\extracolsep{\fill}}l*{7}{c}@{\hspace{10pt}}*{7}{c}}
\toprule
 & \multicolumn{7}{c}{\textbf{PanTS}} & \multicolumn{7}{c}{\textbf{CURVAS-PDACVI}}\\
\cmidrule(lr){2-8}\cmidrule(lr){9-15}
Method & Panc. & Tumor & Veins & Celiac & SMA & Aorta & Mean & Tumor & PV & SMV & Celiac & SMA & Aorta & Mean\\
\midrule
SuperLightNet \cite{yu2025superlightnet} & 75.38 & 39.78 & 77.80 & 64.21 & 76.72 & 90.28 & 70.69 & 52.74 & 77.88 & 69.31 & 62.35 & 72.12 & 81.13 & 69.26\\
nnU-Net~\cite{isensee2021nnu} & 80.16 & 44.65 & 83.41 & 71.63 & 82.26 & 91.93 & 75.67 & 55.43 & 80.43 & 72.87 & 86.64 & 67.76 & 77.66 & 73.46\\
LHU-Net \cite{sadegheih2025lhu} & 78.05 & 36.36 & 79.40 & 65.48 & 78.17 & 91.03 & 71.42 & 55.02 & 77.75 & 69.35 & 65.10 & 77.12 & 87.32 & 71.94\\
TRIUNE-Net \cite{kheyrkhahtriune} & 78.89 & 40.53 & 80.89 & 68.26 & 79.83 & 91.33 & 73.29 & 56.96 & 77.37 & 68.64 & 65.66 & 77.91 & 85.64 & 72.03\\
SegResNet \cite{myronenko20183d} & 78.55 & 42.20 & 81.22 & 68.48 & 79.56 & 91.30 & 73.55 & 58.44 & 78.02 & 70.01 & 63.10 & 73.63 & 82.79 & 71.00\\
VNet~\cite{milletari2016v} & 76.62 & 36.96 & 79.27 & 66.54 & 78.22 & 90.77 & 71.40 & 58.59 & 78.51 & 72.48 & 67.18 & 76.00 & 85.96 & 73.12\\
Swin UNETR-S~\cite{hatamizadeh2021swin} & 76.70 & 41.10 & 78.38 & 65.37 & 77.70 & 90.60 & 71.64 & 49.56 & 77.66 & 66.69 & 61.83 & 72.01 & 83.73 & 68.58\\
MedNeXt-M \cite{roy2023mednext} & 80.16 & 47.97 & \textbf{82.57} & 70.55 & 81.51 & 91.74 & 75.75 & 63.38 & 80.08 & 71.77 & 67.24 & 78.43 & 86.38 & 74.55\\
MedNeXt-S \cite{roy2023mednext} & 80.18 & 47.60 & 82.55 & 70.59 & 81.66 & 91.52 & 75.68 & 59.75 & 79.60 & 70.11 & {\textbf{68.29}} & 78.97 & 85.88 & 73.77\\
CSD-NeXt & \textbf{80.23} & \textbf{52.83} & 82.46 & \textbf{70.75} & \textbf{81.76} & \textbf{91.78} & \textbf{76.63} & \textbf{66.55} & \textbf{81.32} & \textbf{75.65} & 67.89 & \textbf{80.49} & \textbf{87.44} & \textbf{76.56}\\
\bottomrule
\end{tabular*}
\end{table*}

\section{Method}
\label{sec:method}

CSD-NeXt is a lightweight 3D network of compact ConvNeXt-style blocks \cite{roy2023mednext} with kernel size 3, 32 base channels, five resolution levels and two blocks per stage; level $k$ has resolution $1/2^k$ and $32\cdot2^k$ channels. DSG gates the skip connections at levels 1 and 2 ($48^3$ and $24^3$ voxels for a $96^3$ patch), and DDICE is part of the training loss only.

\noindent\textbf{Differential Skip Gate.} Let $s\in\mathbb{R}^{C\times D\times H\times W}$ be an encoder skip feature and $u$ the upsampled decoder feature at the same level. With group normalization $\mathrm{GN}$, DSG computes an evidence map and a background map,
\begin{align}
E &= W_e\,\mathrm{GN}(s),\\
B &= W_x\,\phi\big(\mathrm{BS}(\phi(W_r[\mathrm{GN}(s);\mathrm{GN}(u)]))\big),
\end{align}
{where $\phi$ is ReLU, $W_r$ reduces the number of channels by a factor of four, and $\mathrm{BS}$ is a blind-spot depthwise convolution (kernel $5^3$ with the central $3^3$ taps removed, and dilation 2 at level 1 and 1 at level 2, so that the ring lies about 8 mm from the center). A structure smaller than the hole therefore does not contribute to its own background estimate and is preserved in the residual.} The residual is
\begin{equation}
D=(1-\lambda_0)\,\mathrm{GN}_h\big(E-\lambda\odot B\big),\qquad s'=s+\gamma\odot W_p D,
\end{equation}
with a subtraction strength $\lambda$ for each of four channel groups (heads). It follows the Differential Transformer parameterization \cite{ye2025differential}, $\lambda=\exp(q_1\!\cdot\!k_1)-\exp(q_2\!\cdot\!k_2)+\lambda_0$ with $\lambda_0=0.5$, and is modulated voxel-wise by the decoder context through $2\sigma(W_\lambda\,\mathrm{GN}(u))$. The scale $\gamma$ is initialized to zero, so the gate starts as an identity mapping and is activated progressively during training.

During training only, a class-balanced binary cross-entropy saliency term supervises the residual energy $e=\log(1+\overline{D^2})$ (mean over channels), encouraging high energy on lesion voxels and low energy on the rest of the dilated pancreas.

\noindent\textbf{Differential Dice loss.} Let $R$ be a fixed ring-averaging operator that applies the ring geometry of DSG at full resolution (kernel $5^3$ with the central $3^3$ taps removed, dilation 5, ring at 10 mm), and let $K(x)=x-R(x)$. $K$ maps constants to zero and retains what differs from its surroundings at a scale similar to that of DSG: thin vessels, small lesions and organ boundaries. With softmax probabilities $p_c$ and one-hot labels $y_c$,
\begin{equation}
\mathcal{L}_{\mathrm{DD}}=\frac{1}{|\mathcal{P}|}\sum_{(n,c)\in\mathcal{P}}\Big(1-\frac{2\langle Kp_c,Ky_c\rangle}{\|Kp_c\|^2+\|Ky_c\|^2+\epsilon}\Big),
\end{equation}
where $\mathcal{P}$ contains the foreground classes present in sample $n$. Borders are replicate-padded so that the patch edge creates no artificial contrast. The total loss is $\mathcal{L}=\mathcal{L}_{\mathrm{DC+CE}}+\lambda_{\mathrm{DD}}\mathcal{L}_{\mathrm{DD}}+0.1\,\mathcal{L}_{\mathrm{sal}}$ with $\lambda_{\mathrm{DD}}=0.5$, where $\mathcal{L}_{\mathrm{sal}}$ is the saliency term of DSG.

\noindent\textbf{Post-processing.} Post-processing has three steps. (1) Tumor components smaller than 20 voxels or farther than 5 mm from the predicted pancreas are removed; the largest remaining component is kept, along with components within 20 mm of it or with at least a quarter of its volume. (2) A 96 mm cube centered on the tumor is predicted again with 48 mm of context, and its labels replace the first-pass labels. (3) For each organ, the refined or first-pass labels, with or without components below 10\% of the largest one, are selected by validation Dice as in nnU-Net \cite{isensee2021nnu}, and the organ labels are fused by majority vote with the MedNeXt-S models trained with DSG and with DDICE. {Step 3 leaves the tumor unchanged and is not applied to CURVAS-PDACVI, which also lacks the pancreas label required in step 1.

\noindent\textbf{Vascular involvement grading.} {We compute the contact angle with the clinical CURVAS-PDACVI definition \cite{riera2026assessing} and map it to the three clinical grades. In each axial, coronal and sagittal slice, a vessel boundary pixel (the mask minus its erosion) is in contact if it overlaps or is 8-adjacent to the tumor dilated by one pixel.} The slice angle is $360^\circ$ times the fraction of boundary pixels in contact, and the vessel angle $\theta$ is its maximum over all slices and planes. The grade is 0 for $\theta=0^\circ$, 1 for $0^\circ<\theta\le180^\circ$ and 2 otherwise. To isolate the effect of tumor segmentation, the target of our method, grades are computed from the predicted tumor and the ground-truth vessels.

\section{Experiments}
\label{sec:experiments}

\noindent\textbf{Datasets, metrics, and implementation.}
\label{sec:data}
\label{sec:impl}
We use two CT datasets. From the multi-institutional PanTS dataset \cite{li2026pants}, we use 588 cases with six classes (pancreas, pancreatic lesion, veins, celiac trunk, SMA and aorta), of which 470 are used for training and 118 are held out for testing.{CURVAS-PDACVI contains PDAC CT scans from PANORAMA \cite{alves2024panorama} with annotations of the tumor and five vessels \cite{riera2026assessing}; of its 109 cases, we train on the 64 cases of the official test set and evaluate on the 45 cases of the official training and validation sets.} We report the per-class Dice and, per vessel, the grading accuracy and the macro precision, recall, F1 and specificity against the grades of the ground-truth masks. All models are trained with nnU-Net v2 \cite{isensee2021nnu}: SGD with Nesterov momentum 0.99, an initial learning rate of 0.01 with polynomial decay, weight decay $3\times10^{-5}$, the default data augmentation and no deep supervision. {Training uses $96^3$ patches, a batch size of 8 and 37,500 iterations on two GPUs, with the loss weights fixed in advance. LHU-Net \cite{sadegheih2025lhu}, TRIUNE-Net \cite{kheyrkhahtriune}, SuperLightNet \cite{yu2025superlightnet} and SegResNet \cite{myronenko20183d} (MONAI implementation) follow the same protocol; only the network differs.} All baselines are trained from scratch on both datasets. Because CURVAS-PDACVI provides only 64 training cases, we instead initialized the network with the weights learned on the 470 PanTS cases and fine-tuned on CURVAS-PDACVI.

\noindent\textbf{Segmentation results.} In Table~\ref{tab:main}, CSD-NeXt achieves the best tumor Dice (52.83\%) and mean Dice (76.63\%) on PanTS, while the compact networks reach only 36.36\% to 42.20\% tumor Dice. {CSD-NeXt is nearly as compact as MedNeXt-S, since DSG adds few parameters and DDICE acts only during training, yet it outperforms both the larger MedNeXt-M (47.97\% tumor and 75.75\% mean Dice) and MedNeXt-S (47.60\% tumor Dice). The gain is concentrated on the tumor, whereas the Dice of the pancreas and the vessels remains on par with MedNeXt-S.} Fig.~\ref{fig:case} shows an example. {On CURVAS-PDACVI, MedNeXt-S and MedNeXt-M reach 59.75\% and 63.38\% tumor Dice, whereas CSD-NeXt, achieves 66.55\% tumor and 76.56\% mean Dice and is the best on every vessel except the celiac trunk, where MedNeXt-S is slightly better (68.29\% vs.\ 67.89\%). When trained from scratch on CURVAS-PDACVI alone, CSD-NeXt loses about 1.5 points of tumor Dice, likely because 64 training cases cover too little of the variability in tumor size, shape and contrast. These results suggest that pre-training on a larger dataset transfers knowledge of tumor appearance that a small dataset alone cannot provide.}

\noindent\textbf{Vascular involvement.} 
Table~\ref{tab:vi} compares the grades obtained from the tumor and vessel segmentations predicted by MedNeXt-S and by CSD-NeXt. {CSD-NeXt improves all five aggregate metrics, raising the accuracy from 83.11\% to 87.11\%, the F1 score from 77.08\% to 82.28\% and the specificity from 90.10\% to 92.93\%. Of the 225 test vessels, it grades 196 correctly, compared with 187 for MedNeXt-S, which removes 9 of the 38 errors (23.7\%). Precision and recall increase together (from 78.73\% to 82.52\% and from 75.78\% to 82.18\%), so the gain in one does not come at the expense of the other.

The largest accuracy gains are on the portal vein (82.22\% vs.\ 73.33\%) and the SMV (77.78\% vs.\ 71.11\%), where distinguishing abutment from encasement depends on how far the predicted tumor wraps around the vessel. Their F1 scores rise by 10.41 and 6.47 points, and their combined errors fall from 25 to 18 (28.0\%). The benchmark reports these two veins as the hardest vessels to assess \cite{riera2026assessing}, so the gain is largest where the task is most difficult. Accuracy also improves on the celiac trunk (95.56\% vs.\ 91.11\%), which has the largest F1 gain (87.94\% vs.\ 72.06\%), and on the aorta (91.11\% vs.\ 88.89\%). Only the SMA is slightly lower (88.89\% vs.\ 91.11\%), a difference of a single vessel (40 vs.\ 41 of 45). The low macro scores of the aorta despite its high accuracy most likely reflect a rare grade, on which one error weighs heavily.

Fig.~\ref{fig:vi} shows a case of SMV encasement, where the contact predicted by CSD-NeXt follows the location and extent of the ground-truth contact along the vein. Fig.~\ref{fig:mpr} shows such a contact in the axial, coronal and sagittal planes; because its apparent extent differs between planes, the grade uses the maximum angle over all of them.

\noindent\textbf{Clinical relevance.} Under the NCCN criteria, venous contact beyond $180^\circ$ generally moves a tumor from resectable to borderline resectable, whereas encasement of the SMA or celiac trunk generally indicates locally advanced disease~\cite{nccn2024pancreatic}. CSD-NeXt improves grading most on the veins (80.00\% vs.\ 72.22\%), which inform the first decision, and maintains a high accuracy on these two arteries (92.22\% vs.\ 91.11\%), which inform the second. Because the vessels are fixed to the ground truth, these gains reflect better tumor delineation at the interface, which a higher Dice alone would not guarantee~\cite{riera2026assessing}; notably, the tumor Dice of CSD-NeXt also exceeds the reported inter-reader agreement of 58.4\%~\cite{riera2026assessing}. Part of the gain stems from PanTS pre-training. Most remaining errors are on the veins (18 of 29), where distinguishing abutment from encasement remains the hardest step.

\begin{figure}[h]
\centering
\includegraphics[width=\columnwidth]{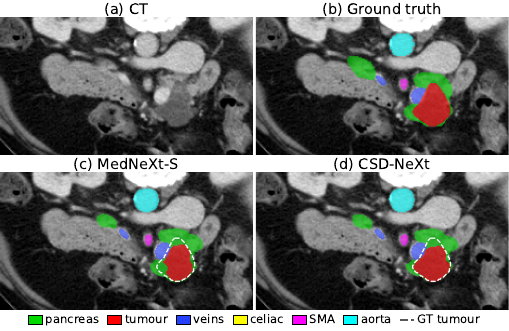}
\caption{Qualitative comparison on a PanTS case. MedNeXt-S misses the left portion of the tumor. The dashed line marks the ground-truth tumor boundary.}
\label{fig:case}
\end{figure}

\begin{table}[h]
\centering
\caption{Vascular involvement grading on CURVAS-PDACVI from the predicted tumor and the ground-truth vessels (\%, macro-averaged).}
\label{tab:vi}
\setlength{\tabcolsep}{1.2pt}
\footnotesize
\begin{tabular}{l*{5}{c}@{\hspace{4pt}}*{5}{c}}
\toprule
 & \multicolumn{5}{c}{\textbf{MedNeXt-S}} & \multicolumn{5}{c}{\textbf{CSD-NeXt (fine-tuned)}}\\
\cmidrule(lr){2-6}\cmidrule(lr){7-11}
Vessel & Acc. & Prec. & Rec. & F1 & Spec. & Acc. & Prec. & Rec. & F1 & Spec.\\
\midrule
PV & 73.33 & 72.00 & 69.79 & 70.32 & 85.54 & 82.22 & 81.06 & 80.51 & 80.73 & 90.75\\
SMV & 71.11 & 72.37 & 71.01 & 71.22 & 85.40 & 77.78 & 77.72 & 78.00 & 77.69 & 88.92\\
Celiac & 91.11 & 72.06 & 72.06 & 72.06 & 94.20 & 95.56 & 87.94 & 87.94 & 87.94 & 95.87\\
SMA & 91.11 & 87.38 & 87.38 & 87.38 & 95.26 & 88.89 & 84.05 & 85.48 & 83.12 & 94.46\\
Aorta & 88.89 & 50.63 & 54.66 & 52.51 & 89.10 & 91.11 & 53.27 & 60.21 & 56.24 & 93.27\\
\midrule
All & 83.11 & 78.73 & 75.78 & 77.08 & 90.10 & \textbf{87.11} & \textbf{82.52} & \textbf{82.18} & \textbf{82.28} & \textbf{92.93}\\
\bottomrule
\end{tabular}
\end{table}

\begin{figure}[h]
\centering
\includegraphics[width=0.9\columnwidth]{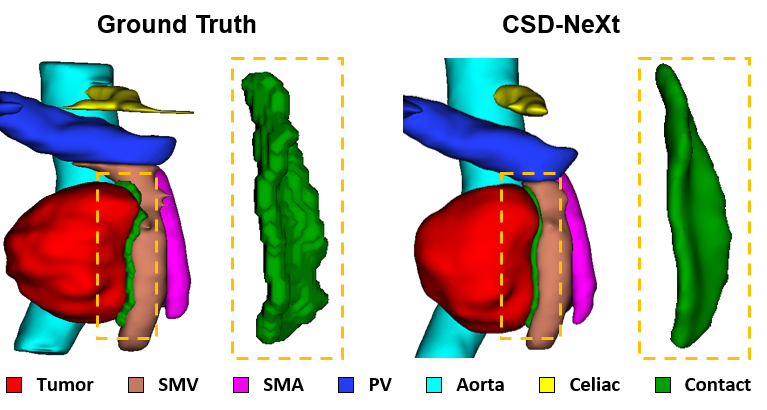}
\caption{SMV encasement on a CURVAS-PDACVI test case, with an enlarged view of the boxed contact region.}
\label{fig:vi}
\end{figure}

\begin{figure}[h]
\centering
\includegraphics[width=0.8\columnwidth]{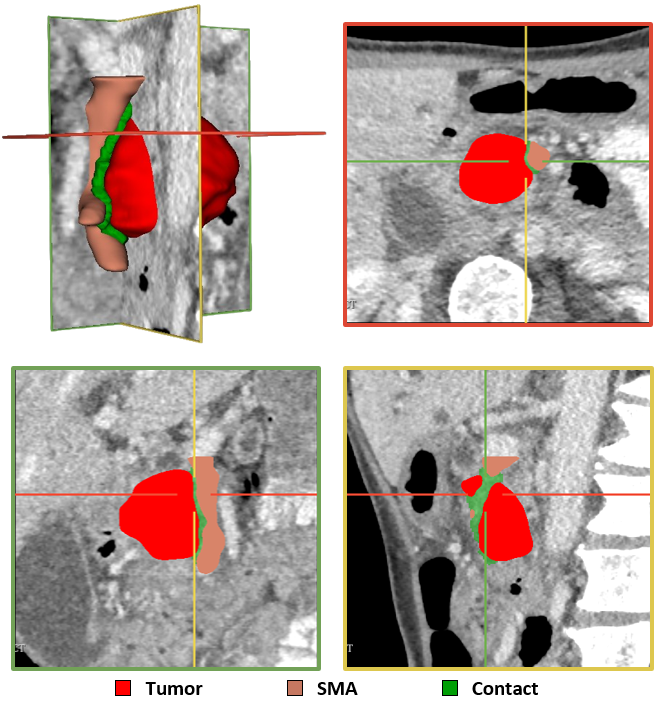}
\caption{3D and multi-planar (axial, coronal, sagittal).}
\label{fig:mpr}
\end{figure}

\noindent\textbf{Ablation study.}
\label{sec:ablation}
Table~\ref{tab:abl} shows that the two modules are complementary. DSG raises the tumor Dice of MedNeXt-S from 47.60\% to 48.86\% at a small cost on the vessels, whereas DDICE slightly improves the veins, celiac trunk and SMA at a small cost on the tumor (47.05\%). Combined with post-processing, CSD-NeXt reaches 52.83\% tumor and 76.63\% mean Dice.

\begin{table}[h]
\centering
\caption{Ablation study on PanTS: Dice (\%) on the 118 test cases. Best per column in bold.}
\label{tab:abl}
\setlength{\tabcolsep}{2.2pt}
\footnotesize
\begin{tabular}{lccccccc}
\toprule
Configuration & Panc. & Tumor & Veins & Celiac & SMA & Aorta & Mean\\
\midrule
MedNeXt-S & 80.18 & 47.60 & 82.55 & 70.59 & 81.66 & 91.52 & 75.68\\
+ DSG & 79.93 & 48.86 & 81.80 & 69.46 & 81.11 & 91.25 & 75.40\\
+ DDICE & 79.90 & 47.05 & \textbf{82.56} & \textbf{70.85} & \textbf{81.81} & 91.46 & 75.60\\
CSD-NeXt & \textbf{80.23} & \textbf{52.83} & 82.46 & 70.75 & 81.76 & \textbf{91.78} & \textbf{76.63}\\
\bottomrule
\end{tabular}
\end{table}

\section{Conclusion}
\label{sec:discussion}

We present CSD-NeXt, a lightweight network that applies center-surround differential learning in its skip connections and in its loss to improve tumor delineation at the tumor-vessel interface. Because the grade is determined by the tumor boundary, improved tumor segmentation translated into improved grading. Pre-trained on PanTS and fine-tuned on the small CURVAS-PDACVI dataset, CSD-NeXt achieves the best tumor Dice and, given the same ground-truth vessels, more accurate grades than MedNeXt-S, with the largest gains on the portal vein and the SMV. When the vessels are also predicted, all networks achieve comparable grading performance, so extending the differential design to the vessels is a natural next step.

\noindent\textbf{Compliance with Ethical Standards}: This study used only publicly available, open-access datasets, so no
ethical approval was required.\\
\noindent\textbf{Acknowledgments}
No funding was received for conducting this study. The authors have no
relevant financial or non-financial interests to disclose.

\bibliographystyle{IEEEbib}
\bibliography{strings,refs}

@article{isensee2021nnu,
  title={nnU-Net: a self-configuring method for deep learning-based biomedical image segmentation},
  author={Isensee, Fabian and Jaeger, Paul F and Kohl, Simon AA and Petersen, Jens and Maier-Hein, Klaus H},
  journal={Nature methods},
  volume={18},
  number={2},
  pages={203--211},
  year={2021},
  publisher={Nature Publishing Group US, New York}
}

@inproceedings{roy2023mednext,
  title={Mednext: transformer-driven scaling of convnets for medical image segmentation},
  author={Roy, Saikat and Koehler, Gregor and Ulrich, Constantin and Baumgartner, Michael and Petersen, Jens and Isensee, Fabian and Jaeger, Paul F and Maier-Hein, Klaus H},
  booktitle={MICCAI},
  pages={405--415},
  year={2023},
  organization={Springer}
}

@inproceedings{sadegheih2025lhu,
  title={Lhu-net: A lean hybrid u-net for cost-efficient, high-performance volumetric segmentation},
  author={Sadegheih, Yousef and Bozorgpour, Afshin and Kumari, Pratibha and Azad, Reza and Merhof, Dorit},
  booktitle={MICCAI},
  pages={326--336},
  year={2025},
  organization={Springer}
}

@inproceedings{kheyrkhahtriune,
  title={TRIUNE-Net: Harmonizing Scale, Shape, and Efficiency in Pancreatic Tumor Segmentation},
  author={Kheyrkhah, Alireza and Karimijafarbigloo, Sanaz and Houshmand, Sina and Azad, Reza and Bagci, Ulas and Merhof, Dorit and Sulaiman, Alaa and others},
  booktitle={MIRASOL},
  year={2026}
}

@inproceedings{yu2025superlightnet,
  title={Superlightnet: Lightweight parameter aggregation network for multimodal brain tumor segmentation},
  author={Yu, Feng and Cao, Jiacheng and Liu, Li and Jiang, Minghua},
  booktitle={2025 IEEE/CVF conference on computer vision and pattern recognition (CVPR)},
  pages={5197--5206},
  year={2025},
  organization={IEEE}
}

@inproceedings{ronneberger2015u,
  title={U-net: Convolutional networks for biomedical image segmentation},
  author={Ronneberger, Olaf and Fischer, Philipp and Brox, Thomas},
  booktitle={MICCAI},
  pages={234--241},
  year={2015},
  organization={Springer}
}

@article{alves2024panorama,
  title={The panorama study protocol: Pancreatic cancer diagnosis-radiologists meet ai},
  author={Alves, Nathalie and Schuurmans, Merlijn and Rutkowski, Dominik and Yakar, Derya and Haldorsen, Ingfrid and Liedenbaum, Marjolein and Molven, Anders and Vendittelli, Phillip and Litjens, Geert and Hermans, Jurgen and others},
  journal={Zenodo},
  year={2024}
}

@article{zhang2025clinically,
  title={A clinically validated 3D deep learning approach for quantifying vascular invasion in pancreatic cancer},
  author={Zhang, Yajiao and Zhang, Haoran and Yang, Yanzhao and Wu, Chao and Zhang, Lei and Xia, Wei and Wang, Xue and Zhang, Xiaohuan and Cao, Lixiu and Liu, Manju and others},
  journal={NPJ Digital Medicine},
  volume={9},
  number={1},
  pages={79},
  year={2025},
  publisher={Nature Publishing Group UK, London}
}

@article{bereska2024artificial,
  title={Artificial intelligence for assessment of vascular involvement and tumor resectability on CT in patients with pancreatic cancer},
  author={Bereska, Jacqueline I and Janssen, Boris V and Nio, C Yung and Kop, Marnix PM and Kazemier, Geert and Busch, Olivier R and Struik, Femke and Marquering, Henk A and Stoker, Jaap and Besselink, Marc G and others},
  journal={European Radiology Experimental},
  volume={8},
  number={1},
  pages={18},
  year={2024},
  publisher={Springer}
}

@inproceedings{viviers2023segmentation,
  title={Segmentation-based assessment of tumor-vessel involvement for surgical resectability prediction of pancreatic ductal adenocarcinoma},
  author={Viviers, Christiaan and Ramaekers, Mark and Valiuddin, Amaan and Hellstr{\"o}m, Terese and Tasios, Nick and van der Ven, John and Jacobs, Igor and Ewals, Lotte and Nederend, Joost and Luyer, Misha and others},
  booktitle={Proceedings of the IEEE/CVF International Conference on Computer Vision},
  pages={2421--2431},
  year={2023}
}

@article{riera2026assessing,
  title={Assessing Pancreatic Ductal Adenocarcinoma Vascular Invasion: the PDACVI Benchmark},
  author={Riera-Marin, Meritxell and Sikha, OK and Rodr{\'\i}guez-Comas, J{\'u}lia and May, Matthias S and Kirscher, Tristan and Coubez, Xavier and Meyer, Philippe and Faisan, Sylvain and Pan, Zhaohong and Zhou, Xiang and others},
  journal={arXiv preprint arXiv:2604.27582},
  year={2026}
}

@misc{nccn2024pancreatic,
  title={{NCCN} Clinical Practice Guidelines in Oncology: Pancreatic Adenocarcinoma},
  author={{National Comprehensive Cancer Network}},
}

@article{li2026pants,
  title={Pants: The pancreatic tumor segmentation dataset},
  author={Li, Wenxuan and Zhou, Xinze and Chen, Qi and Lin, Tianyu and Bassi, Pedro RAS and Chen, Xiaoxi and Ye, Chen and Zhu, Zheren and Ding, Kai and Li, Heng and others},
  journal={Advances in Neural Information Processing Systems},
  volume={38},
  year={2026}
}

@inproceedings{ye2025differential,
  title={Differential transformer},
  author={Ye, Tianzhu and Dong, Li and Xia, Yuqing and Sun, Yutao and Zhu, Yi and Huang, Gao and Wei, Furu},
  booktitle={ICLR},
  volume={2025},
  pages={144--164},
  year={2025}
}

@inproceedings{krull2019noise2void,
  title={Noise2void-learning denoising from single noisy images},
  author={Krull, Alexander and Buchholz, Tim-Oliver and Jug, Florian},
  booktitle={2019 IEEE/CVF conference on computer vision and pattern recognition (CVPR)},
  pages={2124--2132},
  year={2019},
  organization={IEEE}
}

@article{marr1980theory,
  title={Theory of edge detection},
  author={Marr, David and Hildreth, Ellen},
  journal={Proceedings of the Royal Society of London. Series B, Biological Sciences},
  pages={187--217},
  year={1980},
  publisher={JSTOR}
}

@article{ma2021loss,
  title={Loss odyssey in medical image segmentation},
  author={Ma, Jun and Chen, Jianan and Ng, Matthew and Huang, Rui and Li, Yu and Li, Chen and Yang, Xiaoping and Martel, Anne L},
  journal={Medical image analysis},
  volume={71},
  pages={102035},
  year={2021},
  publisher={Elsevier}
}

@inproceedings{myronenko20183d,
  title={3D MRI brain tumor segmentation using autoencoder regularization},
  author={Myronenko, Andriy},
  booktitle={International MICCAI brainlesion workshop},
  pages={311--320},
  year={2018},
  organization={Springer}
}

@inproceedings{milletari2016v,
  title={V-net: Fully convolutional neural networks for volumetric medical image segmentation},
  author={Milletari, Fausto and Navab, Nassir and Ahmadi, Seyed-Ahmad},
  booktitle={2016 fourth international conference on 3D vision (3DV)},
  pages={565--571},
  year={2016},
  organization={Ieee}
}

@inproceedings{hatamizadeh2021swin,
  title={Swin unetr: Swin transformers for semantic segmentation of brain tumors in mri images},
  author={Hatamizadeh, Ali and Nath, Vishwesh and Tang, Yucheng and Yang, Dong and Roth, Holger R and Xu, Daguang},
  booktitle={International MICCAI brainlesion workshop},
  pages={272--284},
  year={2021},
  organization={Springer}
}

\end{document}